\documentclass[11pt]{article}

\usepackage[preprint]{acl}

\usepackage{fontspec}
\usepackage[english]{babel}
\babelfont{rm}[Path=fonts/, Extension=.ttf, UprightFont=*-Regular, BoldFont=*-Bold, ItalicFont=*-Italic, BoldItalicFont=*-BoldItalic]{LiberationSerif}
\babelfont{tt}[Path=fonts/, Extension=.ttf, UprightFont=*, BoldFont=*-Bold]{DejaVuSansMono}
\usepackage{microtype}
\usepackage{xcolor}
\usepackage{graphicx}
\usepackage{booktabs}
\usepackage{adjustbox}
\usepackage{float}
\usepackage{xurl}

\newcommand{\tl}{TurkicLex}
\newcommand{\cts}{CTS}
\newcommand{\word}[1]{\textit{#1}}

\title{TurkicLex: A Lexical Knowledge Graph for the Turkic Languages}

\author{Sherzod Hakimov \\
  University of Potsdam, Germany \\
  firstname.lastname(-at-)uni-potsdam.de}

\begin{document}
\maketitle

\begin{abstract}
We present \tl{}, an open lexical knowledge graph for the Turkic languages. It combines 97 publicly available resources, such as Wiktionary, wordnets, bilingual dictionaries and cognate lists. Words are joined across sources and scripts, and a small set of rules adds concept links and translations between Turkic languages. The graph has 1.90 million entries in 32 Turkic varieties and 4.91 million translations from the sources. We test it in three experiments. On an expert list of basic words in 23 languages, it gives the correct word for 75\% of the concepts, and the best of three LLMs for 65\%. As a dictionary for translation with LLMs, it improves the translations where a model has a low score, but not in the other cases. In topic classification, training data that is translated with the graph helps a classifier for languages that are not in its pre-training data. The experiments show that the graph is most useful for languages that current models do not know well.
\end{abstract}

\section{Introduction}
\label{sec:intro}

A lexical knowledge graph records the words of a language, their forms and meanings, and their relations to words of other languages. Many NLP tasks use such resources. Word sense disambiguation and entity linking need a sense inventory \citep{navigli2009wsd,moro-etal-2014-entity}. Morphological analysers and rule-based machine translation need lexicons and bilingual dictionaries \citep{khanna2021apertium}. Large language models (LLMs) translate low-resource languages better when the prompt contains dictionary entries \citep{lu-etal-2024-chain}, and knowledge from graphs can also be added to language models \citep{gurgurov-etal-2024-adapting,pan2024unifying}.

Such resources exist for English and many European languages. WordNet \citep{miller1995wordnet} was followed by EuroWordNet \citep{vossen1998eurowordnet}, GermaNet \citep{hamp-feldweg-1997-germanet}, plWordNet \citep{maziarz-etal-2016-plwordnet} and others. The Open Multilingual Wordnet and the Collaborative Interlingual Index (CILI) link wordnets through shared concepts \citep{bond-foster-2013-linking,bond-etal-2016-cili}. OntoLex-Lemon is a common Linked Data format for lexicons \citep{mccrae2012lemon,mccrae2017ontolex}. BabelNet combines wordnets, dictionaries and encyclopaedic knowledge for hundreds of languages \citep{navigli2012babelnet,navigli2021tenyears}.

For the Turkic languages, the available resources are spread over many projects. More than thirty Turkic languages are spoken from the Balkans to Siberia. They are written in Latin, Cyrillic and Arabic scripts. There are existing wordnets for four of them: Turkish, Tatar, Uzbek and Uyghur \citep{bakay-etal-2021-turkish,kirillovich2021tatwordnet,agostini-etal-2021-uzwordnet,kahaerjiang2019uyghur}. These wordnets differ in method, format and licence, and they are not linked to each other. For the other languages, there are Wiktionary entries, machine translation dictionaries for some language pairs, cognate lists for a few hundred concepts \citep{savelyev2020turkic} and parallel corpora \citep{mirzakhalov-etal-2021-large}. Most bilingual resources pair a Turkic language with English \citep{kahaerjiang2019uyghur,yeshpanov-etal-2024-kazparc} or Russian \citep{galieva-etal-2017-russian,yeshpanov-etal-2024-kazparc}. Two related languages such as Kazakh and Uzbek are therefore often connected only through a third language. Recent work on Turkic NLP provides corpora, benchmarks and tools \citep{senel-etal-2024-kardes,isbarov2025tumlu,hakimov2026turkicnlp}, but not a common lexical resource.

In this paper, we present \tl{}, an open lexical knowledge graph for the Turkic languages.\footnote{Code: \url{https://github.com/turkic-nlp/turkic-lex}; data: \url{https://zenodo.org/doi/10.5281/zenodo.25563645}} We convert 97 publicly available resources into one knowledge graph, join the words of each language across sources and scripts, and link their senses to Wikidata and CILI. We then infer further concept links and translations with rules. The graph has 1.90 million entries in 32 Turkic varieties, 745k of them in the open part of the release. It has 4.91 million translations from the sources and 465k inferred ones. Our contributions are:
\begin{enumerate}
  \setlength\itemsep{0pt}\setlength\parsep{0pt}\setlength\parskip{0pt}
  \item \textbf{Resource:} to our knowledge, the first openly released lexical knowledge graph that covers the Turkic language family, including Ottoman Turkish, Chagatai and Old Turkic (\S\ref{sec:kg}).
  \item \textbf{Method:} a pipeline that merges resources in different formats and scripts, and rules that infer concept links and translations (\S\ref{sec:method}).
  \item \textbf{Evaluation:} three experiments on basic vocabulary, translation with LLMs and topic classification. They show that the graph is most useful for languages that current models do not know well (\S\ref{sec:eval} and \S\ref{sec:results}).
\end{enumerate}

\section{Related Work}
\label{sec:related}

\paragraph{Lexical graphs and Linked Data.}
OntoLex-Lemon is used to publish Wiktionary (DBnary; \citealp{serasset2015dbnary}), the bilingual dictionaries of Apertium \citep{gracia2018apertiumrdf} and Wikidata Lexemes \citep{nielsen-2020-lexemes}. There are extensions for etymology \citep{khan2018etymology} and for corpus frequencies and attestations \citep{chiarcos-etal-2020-modelling}. Several projects combine such sources. UBY is a lexical resource that merges ten existing lexicons for English and German, among them WordNet, GermaNet and Wiktionary \citep{gurevych-etal-2012-uby}. ConceptNet links words through common-sense relations \citep{speer2017conceptnet}. PanLex collects translations for thousands of language varieties, without word senses \citep{kamholz-etal-2014-panlex}. BabelNet was first built by linking Wikipedia to WordNet and filling gaps with machine translation \citep{navigli2012babelnet}. Later versions also include Wiktionary, Wikidata, OmegaWiki, GeoNames and many wordnets \citep{navigli2021tenyears}, and version 5.3 covers 600 languages.\footnote{\url{https://babelnet.org}}

\paragraph{Inferring translations.}
New translations can be inferred through a third (pivot) language, but pivot words are often ambiguous. One-time inverse consultation filters the pairs by the share of common translations \citep{tanaka-umemura-1994-construction}. Cycle density extends this idea to longer paths \citep{villegas-etal-2016-leveraging,goel2021pivots}. Such methods were compared in the TIAD shared tasks, mostly on European language pairs from Apertium \citep{gracia-etal-2022-tiad}. Other work infers translations through shared concepts \citep{chiarcos-etal-2020-translation} or through Wiktionary \citep{acs-2014-pivot}. For closely related languages, bilingual lexicons were built with pivot constraints \citep{nasution-etal-2016-constraint,nasution2018generalized}, with spelling features, including across scripts \citep{riley-gildea-2018-orthographic,riley2020writing}, and without supervision \citep{bafna-etal-2024-cousin}. \citet{st-arnaud-etal-2017-identifying} identify cognate sets across dictionaries of related languages. The work on Uralic languages by \citet{alnajjar-etal-2020-verdd,alnajjar-etal-2022-using} is closest to ours. It predicts new translations for endangered languages from a graph of multilingual dictionaries. Our rules combine pivot words, shared concepts and a spelling comparison across scripts.

\paragraph{Lexical knowledge and LLMs.}
LLMs are used to build knowledge graphs, and knowledge graphs are used to support LLMs \citep{pan2024unifying}. \citet{lu-etal-2024-chain} add chains of multilingual dictionary entries to the prompt and improve the translation of low-resource languages. \citet{gurgurov-etal-2024-adapting} add graph knowledge through adapters. LLMs are also used to fill wordnet synsets, with human checks \citep{santoro2025latin}.

\begin{figure*}[t]
  \centering
  \includegraphics[width=0.74\textwidth]{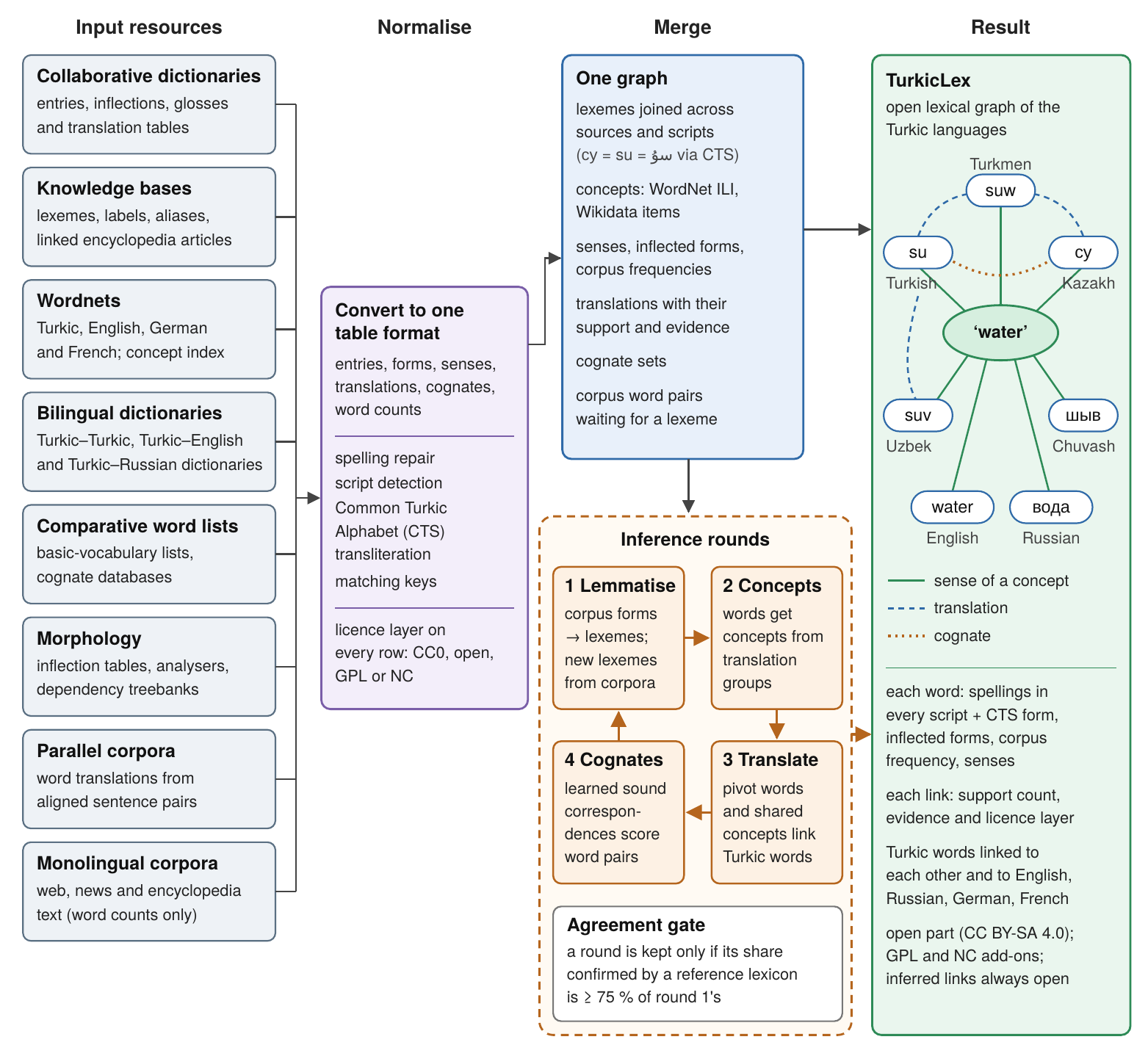}
  \caption{The overall architecture of \tl{}. The input resources are converted and normalised, merged into one graph, and extended by inference. A round is kept only if its links agree with a reference often enough.}
  \label{fig:pipeline}
\end{figure*}

\paragraph{Turkic lexical resources.}
Turkish has two wordnets, BalkaNet \citep{bilgin2004turkish} and KeNet \citep{ehsani2018kenet}. Historical wordnets of modern Turkish were derived from them \citep{oksal-etal-2022-time}. TatWordNet \citep{kirillovich2021tatwordnet} is partly based on a Russian--Tatar thesaurus \citep{galieva-etal-2017-russian}. The Uzbek and Uyghur wordnets are translations of the English WordNet. The Open Multilingual Wordnet has small parts for other Turkic languages, taken from Wiktionary \citep{bond-foster-2013-linking}. The Turklang project in Kazan models a multilingual Turkic thesaurus as a knowledge graph \citep{gatiatullin2020thesaurus,gatiatullin2024model}, but we found no open release of its data. Apertium has morphological transducers and dictionaries for Turkic languages \citep{washington2019apertium}, some of them for several scripts \citep{tyers-etal-2019-biscriptual}. Rule-based translation between Turkic languages was also studied by \citet{tantug-etal-2007-machine}. Further resources are the Starling etymological dictionary in lemon format \citep{chiarcos2016etymology} and induced bilingual dictionaries for five languages \citep{kuriyozov-etal-2020-cross}. Surveys of Turkish and Central Asian Turkic NLP list more resources \citep{coltekin2023turkish,veitsman2024central}. \tl{} combines many of them.

\section{Methodology}
\label{sec:method}

\tl{} is built in four stages (Figure~\ref{fig:pipeline}). We convert the resources into one table format, normalise and transliterate the words, merge all sources into one graph, and infer additional links.

\subsection{Input resources}
\label{sec:method:sources}

We use publicly available resources that can be processed automatically. Of these, 97 contribute content to the release. The main ones are five Wiktionary editions \citep{ylonen-2022-wiktextract} with the translation tables of DBnary \citep{serasset2015dbnary}, Wikidata and the Turkic Wikipedias, the Turkic wordnets and the Open Multilingual Wordnet, Apertium, PanLex and other bilingual dictionaries, and word lists with cognate sets \citep{savelyev2020turkic}. The concepts come from Open English WordNet and CILI \citep{mccrae-etal-2019-english,bond-etal-2016-cili}. We also use inflection tables, treebanks, and monolingual and parallel corpora. From the corpora, we keep only word counts and aligned word pairs. Each source has a licence layer: \texttt{cc0}, \texttt{core} (open licences such as CC~BY-SA), \texttt{gpl} or \texttt{nc} (non-commercial).

\subsection{Normalisation and merging}
\label{sec:method:merge}

All converters write the same tables: entries, forms, senses, translations, cognate sets and word counts. The normalisation keeps the original spelling and adds a repaired one. It removes usage labels and stress marks, replaces look-alike letters of another script, and maps old orthographies to the current one. It also checks the script, adds a transliteration into the Common Turkic Alphabet (\cts{}), a Latin alphabet for all Turkic languages, and computes a matching key with language-specific rules, such as the Turkish rule for \word{I/ı} and \word{İ/i}. In this paper, we write words in Latin letters and add the original spelling in brackets.

The merged tables follow OntoLex-Lemon \citep{mccrae2017ontolex}. An \emph{entry} (lexeme) is one combination of language, matching key and part of speech. Words from different sources are joined as follows:
\begin{itemize}
  \setlength\itemsep{0pt}\setlength\parsep{0pt}\setlength\parskip{0pt}
  \item \textbf{Scripts:} a word in another script is joined to the word in the main script that has at least 80\% of the mentions of its \cts{} spelling. For example, the Kazakh word \word{su} `water' is written in Latin letters in some sources and in Cyrillic letters (\word{су}) in others. Both become one entry.
  \item \textbf{Parts of speech:} a word without a part of speech is joined to the entry with the same spelling and the most sources. The same applies to a word whose part of speech is given by only one dictionary.
  \item \textbf{Spelling variants:} spellings with missing diacritics or with a different use of spaces and hyphens are joined to the full spelling.
\end{itemize}
Concepts and translations are added to the entries:
\begin{itemize}
  \setlength\itemsep{0pt}\setlength\parsep{0pt}\setlength\parskip{0pt}
  \item \textbf{Concepts} come from WordNet and Wikidata. If a wordnet lists a word under a concept, we call this word an \emph{anchor} of the concept.
  \item \textbf{Translations} are stored once for each pair of entries. We record the number and type of the sources that give the pair.
  \item \textbf{Word pairs from corpora and cognate lists} only add links between existing entries. They do not create new ones.
\end{itemize}

\paragraph{Step 1: words from corpora.} We map the word forms of the corpora to entries through the listed inflected forms and by removing suffixes. The suffixes are learned for each language from its listed forms. Frequent words that are not in any source are analysed with TurkicNLP \citep{hakimov2026turkicnlp}, and a classifier decides whether they become new entries. Its thresholds were set per language on samples judged by an LLM, Claude Opus~5.5.

\subsection{Inference}
\label{sec:method:rounds}

Three further steps add links that are not in the sources: links from words to concepts (step~2) and translations between Turkic languages (steps~3 and~4).

\begin{figure*}[t]
  \centering
  \includegraphics[width=0.95\textwidth]{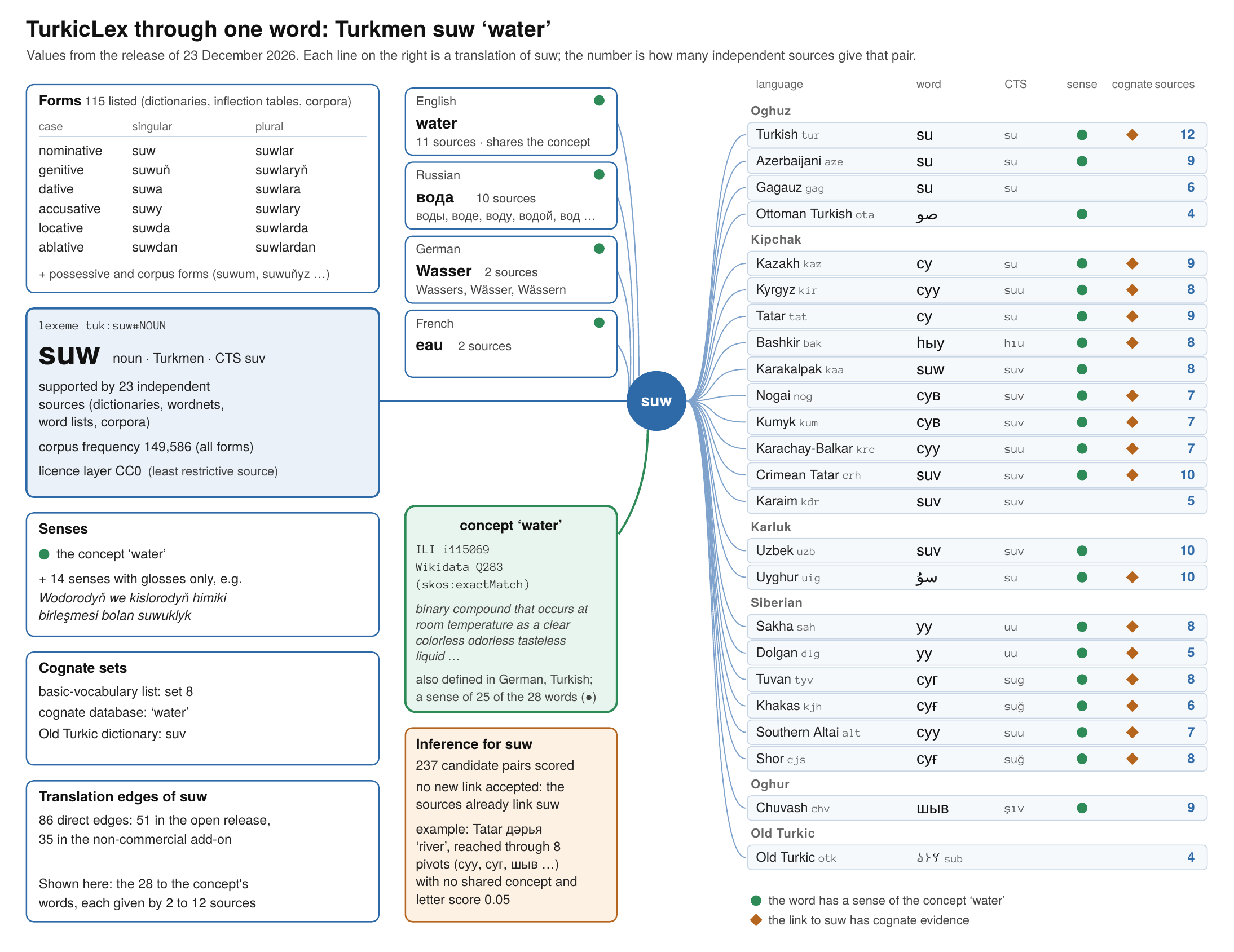}
  \caption{One entry of \tl{}: Turkmen \word{suw} `water'. It is supported by 23 independent sources and has 115 forms, the concept `water' (i115069 in the Interlingual Index, Q283 in Wikidata), cognate sets, and translations into 30 Turkic languages (24 shown) and the four pivot languages. Inference adds no link here, because the sources already give the translations. The Tatar candidate \word{dərya} (\word{дәрья}) `river' is rejected: it is reached through eight pivot words but shares no concept with \word{suw}. The \cts{} column shows each word in the Common Turkic Alphabet, which uses Latin letters.}
  \label{fig:suw}
\end{figure*}

\paragraph{Step 2: words to concepts.} Many words have translations but no concept. We take the concept from the anchors among their translations:
\begin{enumerate}
  \setlength\itemsep{0pt}\setlength\parsep{0pt}\setlength\parskip{0pt}
  \item Wiktionary and DBnary have translation tables. Each table lists the translations of one meaning.
  \item Every anchor in the table votes for its concept. If an anchor has $k$ concepts, each of them gets $1/k$ of a vote.
  \item A concept gets a higher score if its definition shares words with the title of the table.
  \item The best concept is assigned to the table. It needs votes from at least two languages and a clear lead over the second-best one.
\end{enumerate}
A direct translation to an anchor, outside such a table, also counts as $1/k$ of a vote. We accept a link between a word and a concept in three cases:
\begin{itemize}
  \setlength\itemsep{0pt}\setlength\parsep{0pt}\setlength\parskip{0pt}
  \item \textbf{Tier A:} the word has at least two votes for the concept, a translation table supports it, and the votes come from translations in two or more languages.
  \item \textbf{Tier B:} the same, but with translations in only one language.
  \item \textbf{Tier W:} the word is the name of the concept in Wikidata.
\end{itemize}

\paragraph{Step 3: Turkic--Turkic translations.} We compare two words from different Turkic languages. There are three types of evidence that they are translations of each other:
\begin{itemize}
  \setlength\itemsep{0pt}\setlength\parsep{0pt}\setlength\parskip{0pt}
  \item \textbf{Pivot:} a word in a third language is a translation of both words. For example, \word{water} links Turkish \word{su} and Kazakh \word{su}. We do not use pivots with a very large number of translations.
  \item \textbf{Shared concept:} both words are linked to the same concept.
  \item \textbf{Similar spelling:} the \cts{} spellings are similar, on a scale from 0 (different) to 1 (identical).
\end{itemize}
One type alone is not enough, because pivot words often have several meanings and similar words can differ in meaning. We accept a pair in three cases:
\begin{itemize}
  \setlength\itemsep{0pt}\setlength\parsep{0pt}\setlength\parskip{0pt}
  \item similarity of at least 0.75 and a pivot or a shared concept;
  \item similarity of at least 0.5, a pivot and a shared concept;
  \item a shared concept and pivots in at least four languages, with any spelling.
\end{itemize}

\paragraph{Step 4: letter correspondences.} Related words can look different because the sounds of a language changed in a regular way. For example, many Turkic languages have a \word{z} where Chuvash has an \word{r}. The word for `girl' is \word{qız} in Kazakh (\word{қыз}) and \word{xer} in Chuvash (\word{хӗр}). Step~3 misses such pairs. In step~4, we therefore learn from known cognates and translations which letters correspond to each other in two languages. Replacing a letter with a frequent counterpart then costs little when we compare two words. We accept a pair with a similarity of at least 0.75 and a shared concept. These pairs are stored as inferred translations and not as cognates, because they can also be loanwords. All cognate sets in the graph come from the sources.

\paragraph{Thresholds.} We set the thresholds with BabelNet~5.3, which is not part of the graph. We call a concept link \emph{confirmed} if BabelNet lists the word under the same WordNet concept. A translation is confirmed if both words share a synset. The confirmed share measures agreement and not precision, because BabelNet is not complete either. We kept a rule if its confirmed share was close to that of the wordnets among our sources.

\paragraph{Rounds.} Steps 2--4 can be repeated. A second round then uses the links of the first one. We keep a round if its confirmed share is at least 75\% of that of the first round. The first round reached 69\% for concept links and 58\% for translations, and the second one only 25\% and 11\%. We therefore use only the first round. At the end, we repair or remove entries in the wrong script or language.

\section{The TurkicLex Knowledge Graph}
\label{sec:kg}

\begin{table}[!t]
\centering
\small
\begin{adjustbox}{max width=\columnwidth}
\begin {tabular}{lr}%
\toprule &Count\\\midrule %
Turkic varieties (32 attested + Proto-Turkic)&\ensuremath {33}\\%
Languages in total (incl. pivots)&\ensuremath {148}\\%
Turkic entries&\ensuremath {1\mathord {,}904\mathord {,}186}\\%
Entries in total&\ensuremath {3\mathord {,}731\mathord {,}153}\\%
Turkic entries supported by 2+ sources&\ensuremath {615\mathord {,}391}\\%
Turkic entries with corpus frequency&\ensuremath {766\mathord {,}545}\\%
Turkic inflected and variant forms&\ensuremath {8\mathord {,}744\mathord {,}020}\\%
Turkic senses&\ensuremath {1\mathord {,}323\mathord {,}130}\\%
Concepts&\ensuremath {319\mathord {,}505}\\%
Concepts with an ILI identifier&\ensuremath {117\mathord {,}659}\\%
Concepts with a Wikidata item&\ensuremath {29\mathord {,}635}\\%
Translations from the sources (all)&\ensuremath {4\mathord {,}910\mathord {,}144}\\%
Turkic--Turkic translations from the sources&\ensuremath {1\mathord {,}538\mathord {,}217}\\%
Turkic--pivot translations from the sources&\ensuremath {2\mathord {,}846\mathord {,}352}\\%
Inferred Turkic--Turkic translations&\ensuremath {465\mathord {,}174}\\%
Inferred concept links&\ensuremath {134\mathord {,}007}\\%
Cognate sets&\ensuremath {12\mathord {,}287}\\%
Cognate set members&\ensuremath {211\mathord {,}398}\\%
Names of named entities&\ensuremath {27\mathord {,}152\mathord {,}168}\\%
Named entities with a Wikidata item&\ensuremath {5\mathord {,}538\mathord {,}373}\\%
RDF triples in the release&\ensuremath {234\mathord {,}187\mathord {,}658}\\\bottomrule %
\end {tabular}%
\end{adjustbox}
\caption{Size of TurkicLex (release of 23 December 2026). The Turkic numbers include Proto-Turkic. The totals also include the pivot languages English, Russian, German and French.}
\label{tab:summary}
\end{table}

\paragraph{Data model.} \tl{} uses OntoLex-Lemon \citep{mccrae2017ontolex}, LexInfo, SKOS and the Global WordNet schema. We add a small vocabulary (\texttt{tlx:}) for support counts, evidence types, confidence, corpus frequencies and cognate sets. Each language has one \texttt{lime:Lexicon}. The canonical form of an entry has its spellings in every script and its spelling in the Common Turkic Alphabet (\cts{}), which uses Latin letters. Language tags show the script. For example, Kyrgyz `water' is \texttt{"суу"@ky-Cyrl} in Cyrillic and \texttt{"suu"@ky-Latn-x-cts} in \cts{}. The senses of all languages point to the same set of concepts. A translation has a status (attested or inferred), a support count, an evidence type and a confidence value. The confidence is the confirmed share of all links with the same type of evidence (\S\ref{sec:method:rounds}). It is not a probability for a single link. A concept link means that the word can express the concept, not that the two are equivalent. For example, Kazakh \word{ağa} (\word{аға}) `older brother, uncle' is linked to both `male sibling' and `uncle'. The graph is linked to the Interlingual Index (118k links), Wikidata (5.6M) and GeoNames (102k). Figure~\ref{fig:suw} shows the entry of Turkmen \word{suw} `water'.

\paragraph{Size.} The graph has 1.90M Turkic entries (Table~\ref{tab:summary}). The other 1.83M entries are mostly from the pivot languages English, Russian, German and French. About a third of the Turkic entries are supported by two or more independent sources, and 40\% have a corpus frequency. Of the 4.91M translations from the sources, 1.54M are between two Turkic languages.

\begin{figure}[t]
  \centering
  \includegraphics[width=\columnwidth]{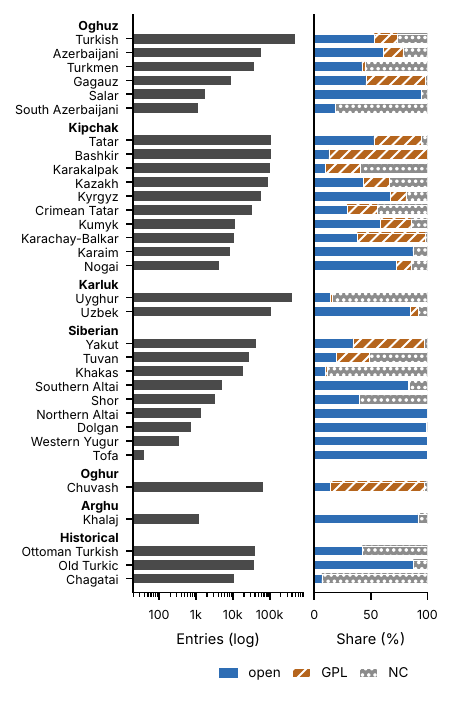}
  \caption{Left: Turkic entries per variety, by branch (log scale). Right: share of the open, GPL and NC parts of the release.}
  \label{fig:langs}
\end{figure}

\begin{table*}[t]
\centering
\small
\begin{adjustbox}{max width=\textwidth}
\begin {tabular}{lrrrrrr}%
\toprule & \multicolumn {4}{c}{All 23 languages} & \multicolumn {2}{c}{First}\\ \cmidrule (lr){2-5}\cmidrule (lr){6-7}&Answered&First&First three&First, not like Turkish&9 larger&14 smaller\\\midrule %
Turkish word (copied)&100.0&42.2&--&0.0&39.8&43.8\\%
\midrule BabelNet&35.3&20.5&25.3&15.9&33.6&12.2\\%
TurkicLex without inferred&84.0&66.7&75.6&57.1&80.6&57.7\\%
TurkicLex&86.6&68.6&78.1&57.7&80.6&60.8\\%
TurkicLex with English&94.0&75.1&85.2&65.7&84.4&69.2\\%
\midrule Gemma 4 31B&100.0&59.4&--&37.3&69.0&53.2\\%
Qwen3.8 27B&68.7&40.1&--&23.5&58.6&28.2\\%
DeepSeek-V4.1-Flash&75.9&65.0&--&53.9&85.2&52.1\\\bottomrule %
\end {tabular}%
\end{adjustbox}
\caption{Expert word list: share of the 250 concepts for which a resource or an LLM gives the word of the expert list (\%, mean over the languages). \emph{Answered}: there is an answer. \emph{First} and \emph{First three}: the first answer, or one of the first three, is correct; a missing answer counts as wrong. \emph{Not like Turkish}: only concepts whose expert word differs from the Turkish word. \emph{With English}: the English word is looked up, too. The LLMs get both words.}
\label{tab:expert}
\end{table*}

\paragraph{Languages.} Turkish (479k entries) and Uyghur (414k) have the most entries (Figure~\ref{fig:langs}). Twenty of the 32 varieties have at least 10k. Dolgan, Western Yugur and Khalaj have between 300 and 1,300, and Tofa has 39. The historical languages are Ottoman Turkish (40k), Old Turkic (37k) and Chagatai (11k).

\paragraph{Corpus coverage.} We measure how many running words of web, news and Wikipedia corpora are an entry or a form in the graph. The share is 77--95\% for 16 languages, for example Turkish, Kazakh, Chuvash and Tuvan. It is lower for Gagauz, Khakas, Southern Altai, Ottoman Turkish and Uyghur (53--71\%), and only 10\% for South Azerbaijani, which has 1k entries. The same corpora also provided word forms and 3,275 of the entries, so this is not a test on unseen text.

\paragraph{Release.} The release has three parts: an open part (CC~BY-SA~4.0; 745k Turkic entries), a GPL add-on (438k) and a non-commercial add-on (722k). If several sources give the same entry or link, it is released under the least restrictive of their licences. The inferred links are the results of our rules, and all of them are in the open part. For 48\% of the inferred translations, the evidence from open sources alone would be enough. The data is available on Zenodo as gzipped N-Quads (\href{https://zenodo.org/doi/10.5281/zenodo.25563645}{doi:10.5281/zenodo.25563645}), with loading scripts, example queries and a list of all input resources.

\newcommand{\tcSeeds}{five}
\newcommand{\tcNAllTLBN}{$+$10.7 ($+$7.7, $+$13.6)}
\newcommand{\tcNAllTL}{$+$17.9 ($+$14.1, $+$21.8)}
\newcommand{\tcNAllBN}{$+$7.3 ($+$4.8, $+$9.7)}
\newcommand{\tcNKnownTLBN}{$+$9.3 ($+$6.0, $+$12.6)}
\newcommand{\tcNKnownTL}{$+$19.4 ($+$15.2, $+$23.6)}
\newcommand{\tcNKnownBN}{$+$10.0 ($+$6.9, $+$13.2)}
\newcommand{\tcNUnknownTLBN}{$+$11.8 ($+$8.1, $+$15.5)}
\newcommand{\tcNUnknownTL}{$+$16.7 ($+$12.4, $+$21.0)}
\newcommand{\tcNUnknownBN}{$+$4.9 ($+$2.1, $+$7.6)}
\newcommand{\tcXAllTLBN}{$+$1.2 (0.0, $+$2.4)}
\newcommand{\tcXAllTL}{$+$2.0 ($+$0.6, $+$3.4)}
\newcommand{\tcXAllBN}{$+$0.9 ($-$0.5, $+$2.2)}
\newcommand{\tcXKnownTLBN}{$+$0.4 ($-$1.1, $+$2.0)}
\newcommand{\tcXKnownTL}{$-$0.8 ($-$2.1, $+$0.6)}
\newcommand{\tcXKnownBN}{$-$1.2 ($-$2.6, $+$0.2)}
\newcommand{\tcXUnknownTLBN}{$+$1.8 ($+$0.2, $+$3.3)}
\newcommand{\tcXUnknownTL}{$+$4.4 ($+$2.3, $+$6.5)}
\newcommand{\tcXUnknownBN}{$+$2.6 ($+$0.5, $+$4.7)}
\newcommand{\mtAllBN}{$+$0.3 ($+$0.1, $+$0.5)}
\newcommand{\mtAllTL}{$+$0.6 ($+$0.3, $+$1.0)}
\newcommand{\mtWeakBN}{$+$1.1 ($+$0.7, $+$1.4)}
\newcommand{\mtWeakTL}{$+$2.5 ($+$2.0, $+$3.1)}
\newcommand{\mtStrongBN}{$-$0.6 ($-$0.8, $-$0.3)}
\newcommand{\mtStrongTL}{$-$1.4 ($-$1.8, $-$0.9)}
\newcommand{\mtScriptAllBN}{$+$0.1 ($-$0.1, $+$0.3)}
\newcommand{\mtScriptAllTL}{$+$0.4 ($+$0.1, $+$0.7)}
\newcommand{\mtScriptWeakBN}{$+$0.9 ($+$0.5, $+$1.3)}
\newcommand{\mtScriptWeakTL}{$+$2.3 ($+$1.7, $+$3.0)}
\newcommand{\mtScriptStrongBN}{$-$0.6 ($-$0.8, $-$0.4)}
\newcommand{\mtScriptStrongTL}{$-$1.5 ($-$1.8, $-$1.1)}
\newcommand{\mtWeakGemma}{$+$2.6 ($+$2.0, $+$3.5)}
\newcommand{\mtStrongGemma}{$-$1.0 ($-$1.5, $-$0.4)}
\newcommand{\mtWeakQwen}{$+$3.7 ($+$3.0, $+$4.5)}
\newcommand{\mtStrongQwen}{$-$1.1 ($-$1.8, $+$0.1)}
\newcommand{\mtWeakDeepSeek}{$+$0.1 ($-$0.9, $+$1.0)}
\newcommand{\mtStrongDeepSeek}{$-$1.9 ($-$2.3, $-$1.3)}
\newcommand{\mtWrongNone}{0.9\%}
\newcommand{\mtWrongBN}{0.5\%}
\newcommand{\mtWrongTL}{0.1\%}
\newcommand{\mtNote}{}
\newcommand{\spec}[1]{\par\vspace{1pt}\noindent\textbf{#1:}\ }

\section{Experimental Setup}
\label{sec:eval}

We test \tl{} in three tasks and compare it with BabelNet~5.3 \citep{navigli2021tenyears}, a multilingual resource that also includes 27 Turkic languages. Words are looked up in the same way in both resources. Two of the tasks also use three open-weight LLMs: Gemma~4 31B, Qwen3.8 27B and DeepSeek-V4.1-Flash.

\subsection{Basic vocabulary}
\label{sec:setup:basic}

\begin{table}[t]
\centering
\small
\begin{adjustbox}{max width=\columnwidth}
\begin {tabular}{lrrr}%
\toprule Model&None&BabelNet&TurkicLex\\\midrule %
Gemma 4 31B&38.6&38.7&39.3\\%
Qwen3.8 27B&36.5&37.7&38.9\\%
DeepSeek-V4.1-Flash&43.4&42.9&42.3\\%
\midrule Mean&39.5&39.8&40.1\\%
\midrule Gain in weak directions&&$+$1.1&$+$2.5\\%
Gain in strong directions&&$-$0.6&$-$1.4\\\bottomrule %
\end {tabular}%
\end{adjustbox}
\caption{Translation on FLORES+ (chrF++, mean of 18 directions), without a dictionary and with entries from BabelNet or \tl{}. The last two rows show the mean gain over no dictionary, for directions with a score below 40 without a dictionary (\emph{weak}) and for the others (\emph{strong}).\mtNote}
\label{tab:mt}
\end{table}
\begin{table*}[t]
\centering
\small
\begin{adjustbox}{max width=\textwidth}
\begin {tabular}{lrrrrrrrrrr}%
\toprule & \multicolumn {2}{c}{Words translated} & \multicolumn {4}{c}{Character n-grams} & \multicolumn {4}{c}{XLM-R}\\ \cmidrule (lr){2-3}\cmidrule (lr){4-7}\cmidrule (lr){8-11}Test language&BN&TL&Turkish&BN&TL&Real&Turkish&BN&TL&Real\\\midrule %
Bashkir&\ensuremath {37.6}&\ensuremath {50.7}&\ensuremath {28.9}&\ensuremath {34.3}&\ensuremath {56.4}&76.5&\ensuremath {61.2}&\ensuremath {64.1}&\ensuremath {67.6}&68.0\\%
Chuvash&\ensuremath {30.8}&\ensuremath {63.6}&\ensuremath {26.5}&\ensuremath {34.3}&\ensuremath {53.9}&--&\ensuremath {54.5}&\ensuremath {61.2}&\ensuremath {63.3}&--\\%
Crimean Tatar&\ensuremath {21.7}&\ensuremath {62.4}&\ensuremath {57.4}&\ensuremath {56.9}&\ensuremath {55.9}&71.6&\ensuremath {77.2}&\ensuremath {75.0}&\ensuremath {76.6}&79.6\\%
Karakalpak&\ensuremath {8.9}&\ensuremath {32.6}&\ensuremath {37.7}&\ensuremath {39.5}&\ensuremath {45.6}&--&\ensuremath {61.8}&\ensuremath {60.0}&\ensuremath {60.2}&--\\%
Tatar&\ensuremath {40.1}&\ensuremath {67.5}&\ensuremath {27.9}&\ensuremath {37.7}&\ensuremath {58.3}&71.6&\ensuremath {63.5}&\ensuremath {67.5}&\ensuremath {70.4}&76.2\\%
Turkmen&\ensuremath {29.5}&\ensuremath {65.3}&\ensuremath {44.6}&\ensuremath {52.9}&\ensuremath {54.4}&75.0&\ensuremath {54.0}&\ensuremath {60.0}&\ensuremath {62.7}&68.1\\%
Tuvan&\ensuremath {12.2}&\ensuremath {35.6}&\ensuremath {27.0}&\ensuremath {28.4}&\ensuremath {42.2}&--&\ensuremath {60.3}&\ensuremath {62.8}&\ensuremath {62.4}&--\\%
\midrule Azerbaijani&\ensuremath {49.4}&\ensuremath {73.6}&\ensuremath {55.4}&\ensuremath {61.8}&\ensuremath {60.3}&72.1&\ensuremath {86.4}&\ensuremath {84.7}&\ensuremath {85.4}&84.5\\%
Kazakh&\ensuremath {45.7}&\ensuremath {76.7}&\ensuremath {27.9}&\ensuremath {34.8}&\ensuremath {59.8}&72.1&\ensuremath {82.9}&\ensuremath {82.8}&\ensuremath {84.5}&84.4\\%
Kyrgyz&\ensuremath {44.1}&\ensuremath {68.6}&\ensuremath {26.5}&\ensuremath {41.2}&\ensuremath {53.4}&73.0&\ensuremath {83.3}&\ensuremath {82.7}&\ensuremath {81.3}&83.7\\%
South Azerbaijani&\ensuremath {25.6}&\ensuremath {10.1}&\ensuremath {25.5}&\ensuremath {25.5}&\ensuremath {26.0}&70.6&\ensuremath {72.5}&\ensuremath {71.5}&\ensuremath {71.2}&80.7\\%
Uyghur&\ensuremath {27.9}&\ensuremath {68.8}&\ensuremath {24.0}&\ensuremath {47.5}&\ensuremath {60.3}&79.4&\ensuremath {73.1}&\ensuremath {72.4}&\ensuremath {76.4}&82.3\\%
Uzbek&\ensuremath {42.9}&\ensuremath {72.2}&\ensuremath {39.7}&\ensuremath {48.5}&\ensuremath {55.4}&69.1&\ensuremath {80.9}&\ensuremath {77.8}&\ensuremath {75.9}&82.5\\%
\midrule Mean&\ensuremath {32.0}&\ensuremath {57.5}&\ensuremath {34.5}&\ensuremath {41.8}&\ensuremath {52.5}&--&\ensuremath {70.1}&\ensuremath {71.0}&\ensuremath {72.1}&--\\\bottomrule %
\end {tabular}%
\end{adjustbox}
\caption{Topic classification: accuracy (\%) on SIB-200 when the classifier is trained on Turkish sentences, untranslated (\emph{Turkish}) or translated word by word with BabelNet (BN) or \tl{} (TL). \emph{Real}: trained on real sentences of the test language, where SIB-200 has them. \emph{Words translated}: share of the training words (\%). Top: languages that are not in the training data of XLM-R. Middle: languages that are. XLM-R: mean of \tcSeeds{} runs.}
\label{tab:topic}
\end{table*}

The task is to find the word for a basic concept.

\spec{Input} a target language and the Turkish word of a concept, for example Tuvan and \word{su} `water'. The LLMs also get the English word, and we test \tl{} with and without it.
\spec{Output} one word in the target language, for example \word{sug} (суг).
\spec{Data} 250 concepts in 28 languages from the Turkic basic vocabulary of \citet{savelyev2020turkic}, in which experts give the words. BabelNet has 23 of the languages. The list is also one of our sources, but it adds no translations to the graph.
\spec{Systems} BabelNet, \tl{} and the LLMs. The lexicons give their best-ranked word. The baseline copies the Turkish word.
\spec{Metric} accuracy, the share of concepts for which the answer matches the expert word (Appendix~\ref{app:expert}).

\subsection{Translation with dictionary entries}
\label{sec:setup:mt}

The task is to translate a sentence between two Turkic languages with an LLM and a dictionary, following \citet{lu-etal-2024-chain}.

\spec{Input} a sentence and up to three translations for each content word from BabelNet or \tl{}. The baseline has no dictionary entries.
\spec{Output} the sentence in the target language.
\spec{Data} 100 sentences of FLORES+ \citep{nllb2024,burchell-etal-2024-findings} in 18 directions between 13 languages.
\spec{Systems} the three LLMs (Appendix~\ref{app:mt}).
\spec{Metric} chrF++ \citep{popovic-2017-chrf}. We call a direction \emph{weak} for a model if the score of the baseline is below 40, and \emph{strong} otherwise.

\subsection{Topic classification}
\label{sec:setup:topic}

The task is to classify a sentence in a language without training data. The training data is translated from Turkish word by word with a lexicon \citep{yong-etal-2024-lexc}.

\spec{Input} a sentence in the target language.
\spec{Output} one of seven topics, for example \emph{health}.
\spec{Data} SIB-200 \citep{adelani-etal-2024-sib} in 13 Turkic languages, with 701 training sentences. The baseline is trained on the untranslated Turkish sentences. For ten languages, we also train on real sentences for reference.
\spec{Systems} a logistic regression on character n-grams and XLM-R \citep{conneau-etal-2020-unsupervised}, which was pre-trained on many languages (Appendix~\ref{app:topic}).
\spec{Metric} accuracy.

\section{Results}
\label{sec:results}

\paragraph{Basic vocabulary.} \tl{} gives the correct word much more often than BabelNet, mainly because it covers more words (Table~\ref{tab:expert}). It is also better for the words that differ from Turkish. The best LLM, DeepSeek, is as good as \tl{} with English in the larger languages, but clearly worse in the smaller ones. If \tl{} gives the words that DeepSeek does not know, the accuracy rises from 65\% to 79\%. This indicates that \tl{} is most useful for smaller languages, and that it can fill gaps in the knowledge of LLMs. For five small languages, such as Tofa and Salar, our sources have few translations (Appendix Table~\ref{tab:expertlangs}).

\paragraph{Translation with dictionary entries.} The entries help in weak directions, and the gain with \tl{} is about twice that with BabelNet (Table~\ref{tab:mt}), because it covers more words (Appendix~\ref{app:mt}). In strong directions, the entries of both resources lower the score. A possible reason is that they are base forms, chosen without context. This indicates that \tl{} is useful as a dictionary for languages that a model does not translate well, but not in the other cases.

\paragraph{Topic classification.} The n-gram classifier knows only the training sentences, and it is much better with \tl{} than with BabelNet (Table~\ref{tab:topic}). For XLM-R, the gain comes from the seven languages that are not in its training data (\tcXUnknownTL{} points with \tl{}). For the four of them with real training sentences, \tl{} closes more than half of the gap to a classifier trained on these. For the other six languages, the lexicons do not help on average. This indicates that \tl{} can help to create training data for such languages.

\section{Conclusion}
\label{sec:conclusion}

We presented \tl{}, an open lexical knowledge graph for the Turkic languages. It combines 97 resources and has 1.90 million entries in 32 varieties. The entries are joined across scripts, and rules add concept links and translations. Three experiments show where the graph is useful. It knows more basic words of the smaller languages than the LLMs we tested, and it can fill in the words that an LLM does not know. As a dictionary in the prompt, it improves translations where a model has a low score. As a source of training data, it improves topic classification for languages that are not in the training data of the classifier. Where a model already knows a language well, the graph does not help. We plan to add more resources and a way to correct the graph.

\section*{Limitations}

\textbf{Inferred links:} we removed the Apertium dictionaries from the graph and inferred the translations again. Apertium confirms 81\% of the inferred pairs, but only 53\% of those that no other source has. This test covers 17 pairs of 13 languages, and none of the smallest ones. The confirmed share in BabelNet is not an independent test, because we used it to set the thresholds.
\textbf{Merging:} we did not measure how often the merging across scripts (66k entries) or the repair of parts of speech wrongly joins different words.
\textbf{Sources:} the quality differs between languages and depends on the sources. Links from the Uzbek and Uyghur wordnets and from aligned corpora agree less often with BabelNet than those from Wiktionary and other dictionaries. For several smaller languages, many entries are in the non-commercial add-on.
\textbf{Expert word list:} the words are compared by rough sound classes, so small differences in spelling are not counted. BabelNet is looked up only through Turkish, because our extraction has no English words.
\textbf{Translation test:} we use three models, 100 sentences and an automatic metric. The intervals show the variation between sentences, not between languages or domains.
\textbf{Topic classification:} the test sets have 204 sentences (114 for Karakalpak), and we use only Turkish as the source language.
\textbf{Identifiers:} the identifiers of the graph cannot be opened in a browser yet.

\section*{Ethical Considerations}

All input resources are publicly available. Entries and links from the sources keep the licence of a source that contains them, and all resources are listed in the attribution file. Sources that do not allow a derived release are left out. Online dictionaries are released only in the non-commercial add-on, and we will remove a source if its rights holder asks us to. From corpora, we use only word counts and aligned word pairs, and no running text. The graph can contain errors and biases of its sources, for example outdated or offensive words in historical dictionaries. Inferred links can be wrong. They are marked as inferred, with their evidence and confidence.

\appendix
\raggedbottom
\makeatletter\setlength{\@fptop}{0pt}\makeatother 
\setlength{\textfloatsep}{12pt}\setlength{\dbltextfloatsep}{12pt}\setlength{\floatsep}{10pt}
\section{Basic Vocabulary}
\label{app:expert}

\paragraph{Data.} The list of \citet{savelyev2020turkic} has 254 concepts. We leave out four that are endings in Turkic (\word{at}, \word{in}, \word{not}, \word{with}), and two varieties that are not in \tl{}. This gives 6,579 pairs of concept and language. The Turkish words come from the same list, in Turkish spelling.

\paragraph{Lookup.} In both resources, words with the part of speech of the concept and in the main script of the language come first. \tl{} is ranked by the number of sources, and BabelNet by the number of shared synsets. From \tl{}, we leave out translations that rest only on comparative word lists or were accepted only by step~4, because step~4 uses the cognate sets of the list.

\paragraph{Matching.} The answer is transliterated into the \cts{}. Then both words are reduced to sound classes: four classes of vowels, no difference between voiced and voiceless consonants, and no vowel length. Two words match if their edit similarity is at least 0.75. For verbs, the list gives the stem, so we compare it with the beginning of the answer. The expert words of two different concepts match in only 0.5\% of the cases.

\paragraph{LLMs.} There is one prompt per word, for example: ``What is the most common word for `water' (Turkish: su) in Tuvan? Write it in Cyrillic letters. If you do not know the word, write a question mark. Do not explain anything. Reply only with the word, in the form \texttt{<word>...</word>}.'' For verbs, we ask for the dictionary form. The models and settings are those of Appendix~\ref{app:mt}. Some replies of Gemma and Qwen have the word itself as the tag (\texttt{<su>}), and we accept them.

\paragraph{Details of the results.} For the concepts that BabelNet answers, it is correct in 58\% of the cases and \tl{} in 85\%. If only an inferred translation gives an answer, it is correct in 74\% of 200 cases. The difference between \tl{} with English and DeepSeek is $-$0.8 ($-$2.6, $+$0.8) points in the nine larger languages and $+$17.1 ($+$14.5, $+$19.7) in the 14 smaller ones.

\begin{table}[!tb]
\centering
\footnotesize
\setlength{\tabcolsep}{3pt}
\begin{adjustbox}{max width=\columnwidth}
\begin {tabular}{lrrrrrrrr}%
\toprule & & & \multicolumn {3}{c}{TurkicLex} & \multicolumn {3}{c}{LLMs}\\ \cmidrule (lr){4-6}\cmidrule (lr){7-9}Language&copied&BN&sources&all&+ En.&Gem.&Qwen&DS\\\midrule %
Azerbaijani&\ensuremath {69.9}&\ensuremath {37.2}&\ensuremath {91.6}&\ensuremath {91.6}&\ensuremath {91.2}&\ensuremath {87.9}&\ensuremath {78.7}&\ensuremath {90.4}\\%
Kazakh&\ensuremath {38.3}&\ensuremath {33.3}&\ensuremath {83.5}&\ensuremath {83.5}&\ensuremath {87.2}&\ensuremath {88.5}&\ensuremath {79.8}&\ensuremath {90.1}\\%
Turkmen&\ensuremath {59.2}&\ensuremath {32.6}&\ensuremath {82.8}&\ensuremath {83.3}&\ensuremath {87.6}&\ensuremath {81.1}&\ensuremath {66.1}&\ensuremath {88.0}\\%
Kyrgyz&\ensuremath {41.4}&\ensuremath {45.9}&\ensuremath {82.8}&\ensuremath {82.8}&\ensuremath {86.5}&\ensuremath {79.5}&\ensuremath {64.3}&\ensuremath {88.9}\\%
Tatar&\ensuremath {25.3}&\ensuremath {38.4}&\ensuremath {81.6}&\ensuremath {81.6}&\ensuremath {83.3}&\ensuremath {62.9}&\ensuremath {54.3}&\ensuremath {85.7}\\%
Uzbek&\ensuremath {44.1}&\ensuremath {29.3}&\ensuremath {81.5}&\ensuremath {81.5}&\ensuremath {84.2}&\ensuremath {87.8}&\ensuremath {73.0}&\ensuremath {88.3}\\%
Crimean Tatar&\ensuremath {69.4}&\ensuremath {26.9}&\ensuremath {78.5}&\ensuremath {78.9}&\ensuremath {80.6}&\ensuremath {72.3}&\ensuremath {59.5}&\ensuremath {79.3}\\%
Bashkir&\ensuremath {20.9}&\ensuremath {34.0}&\ensuremath {78.7}&\ensuremath {78.3}&\ensuremath {81.1}&\ensuremath {51.2}&\ensuremath {43.0}&\ensuremath {80.3}\\%
Sakha&\ensuremath {19.8}&\ensuremath {31.2}&\ensuremath {76.8}&\ensuremath {77.2}&\ensuremath {84.4}&\ensuremath {22.8}&\ensuremath {13.9}&\ensuremath {67.9}\\%
Khakas&\ensuremath {32.9}&\ensuremath {11.1}&\ensuremath {72.0}&\ensuremath {73.3}&\ensuremath {75.3}&\ensuremath {43.6}&\ensuremath {11.9}&\ensuremath {48.6}\\%
Uyghur&\ensuremath {50.6}&\ensuremath {27.2}&\ensuremath {72.0}&\ensuremath {72.4}&\ensuremath {76.6}&\ensuremath {65.3}&\ensuremath {53.6}&\ensuremath {77.8}\\%
Tuvan&\ensuremath {34.9}&\ensuremath {18.5}&\ensuremath {70.7}&\ensuremath {71.1}&\ensuremath {78.9}&\ensuremath {41.8}&\ensuremath {17.7}&\ensuremath {55.2}\\%
Southern Altai&\ensuremath {36.8}&\ensuremath {11.2}&\ensuremath {70.7}&\ensuremath {70.7}&\ensuremath {78.9}&\ensuremath {51.7}&\ensuremath {8.3}&\ensuremath {29.8}\\%
Chuvash&\ensuremath {8.6}&\ensuremath {24.1}&\ensuremath {70.7}&\ensuremath {70.7}&\ensuremath {81.5}&\ensuremath {17.2}&\ensuremath {14.7}&\ensuremath {77.2}\\%
Karachay-Balkar&\ensuremath {44.6}&\ensuremath {14.9}&\ensuremath {69.8}&\ensuremath {69.4}&\ensuremath {71.9}&\ensuremath {54.5}&\ensuremath {33.9}&\ensuremath {58.3}\\%
Gagauz&\ensuremath {75.0}&\ensuremath {11.4}&\ensuremath {62.7}&\ensuremath {69.1}&\ensuremath {69.9}&\ensuremath {76.3}&\ensuremath {75.0}&\ensuremath {72.9}\\%
Kumyk&\ensuremath {48.4}&\ensuremath {11.9}&\ensuremath {61.5}&\ensuremath {68.9}&\ensuremath {83.6}&\ensuremath {59.4}&\ensuremath {27.0}&\ensuremath {52.5}\\%
Shor&\ensuremath {38.2}&\ensuremath {8.4}&\ensuremath {58.0}&\ensuremath {58.0}&\ensuremath {60.9}&\ensuremath {45.0}&\ensuremath {2.5}&\ensuremath {23.5}\\%
Old Turkic&\ensuremath {53.1}&\ensuremath {0.0}&\ensuremath {55.3}&\ensuremath {55.7}&\ensuremath {52.2}&\ensuremath {60.5}&\ensuremath {46.1}&\ensuremath {64.0}\\%
Nogai&\ensuremath {46.8}&\ensuremath {6.9}&\ensuremath {46.4}&\ensuremath {54.8}&\ensuremath {77.8}&\ensuremath {63.3}&\ensuremath {25.8}&\ensuremath {42.3}\\%
Dolgan&\ensuremath {19.9}&\ensuremath {7.7}&\ensuremath {40.7}&\ensuremath {41.6}&\ensuremath {50.2}&\ensuremath {22.2}&\ensuremath {1.8}&\ensuremath {19.0}\\%
Karakalpak&\ensuremath {41.4}&\ensuremath {8.0}&\ensuremath {30.8}&\ensuremath {35.4}&\ensuremath {66.7}&\ensuremath {75.5}&\ensuremath {53.6}&\ensuremath {77.2}\\%
Karaim&\ensuremath {52.0}&\ensuremath {2.4}&\ensuremath {14.1}&\ensuremath {27.4}&\ensuremath {37.5}&\ensuremath {55.2}&\ensuremath {18.1}&\ensuremath {38.3}\\%
Khalaj&\ensuremath {43.4}&\ensuremath {0.0}&\ensuremath {12.1}&\ensuremath {24.2}&\ensuremath {52.2}&\ensuremath {46.2}&\ensuremath {19.8}&\ensuremath {23.6}\\%
Salar&\ensuremath {43.9}&\ensuremath {0.0}&\ensuremath {12.1}&\ensuremath {17.8}&\ensuremath {47.7}&\ensuremath {18.2}&\ensuremath {0.0}&\ensuremath {31.3}\\%
Northern Altai&\ensuremath {44.3}&\ensuremath {0.0}&\ensuremath {11.4}&\ensuremath {13.1}&\ensuremath {48.9}&\ensuremath {57.0}&\ensuremath {10.5}&\ensuremath {15.2}\\%
Western Yugur&\ensuremath {39.5}&\ensuremath {0.0}&\ensuremath {0.9}&\ensuremath {1.3}&\ensuremath {6.1}&\ensuremath {38.2}&\ensuremath {1.3}&\ensuremath {7.5}\\%
Tofa&\ensuremath {33.5}&\ensuremath {0.0}&\ensuremath {0.0}&\ensuremath {0.0}&\ensuremath {0.0}&\ensuremath {16.3}&\ensuremath {0.0}&\ensuremath {15.5}\\\bottomrule %
\end {tabular}%
\end{adjustbox}
\caption{Expert word list: share of the concepts (\%) with a correct first answer per language. \emph{Copied}: the Turkish word itself. \emph{Sources}: without inferred translations. \emph{+ En.}: the English word is looked up, too. LLMs: Gemma~4 31B, Qwen3.8 27B and DeepSeek-V4.1-Flash (DS).}
\label{tab:expertlangs}
\end{table}

\begin{figure}[t]
\centering
\setlength{\fboxsep}{4pt}
\fbox{\begin{minipage}{0.93\columnwidth}
\footnotesize\raggedright
\newcommand{\slot}[1]{\textcolor{blue!60!black}{\textit{[#1]}}}
\setlength{\parskip}{2pt}
\textbf{System}\par
You are a professional translator between Turkic languages.\par
\textbf{User}\par
Translate the following \slot{source language} sentence into \slot{target language}. Do not explain anything. Reply only with the translation, in the form \texttt{<translation>...</translation>}.\par
\textcolor{black!55}{\scriptsize --- only with a dictionary ---}\par
Dictionary entries (\slot{source language} $\rightarrow$ \slot{target language}; they may be incomplete, ambiguous or in the base form):\\
- \slot{source word 1}: \slot{up to 3 translations}\\
- \slot{source word 2}: \slot{up to 3 translations}\\
- \ldots\par
\textcolor{black!55}{\scriptsize -------------------------------}\par
\slot{source language}: \slot{source sentence}
\end{minipage}}
\caption{Prompt template of the translation task. The dictionary part is left out in the baseline.}
\label{fig:prompt}
\end{figure}

\section{Translation with Dictionary Entries}
\label{app:mt}

\begin{table*}[!tb]
\centering
\footnotesize
\setlength{\tabcolsep}{5pt}
\begin{adjustbox}{max width=\textwidth}
\begin {tabular}{llrrrrrrrrrrr}%
\toprule & & \multicolumn {2}{c}{Words (\%)} & \multicolumn {3}{c}{Gemma 4 31B} & \multicolumn {3}{c}{Qwen3.8 27B} & \multicolumn {3}{c}{DeepSeek-V4.1-Flash}\\ \cmidrule (lr){3-4}\cmidrule (lr){5-7}\cmidrule (lr){8-10}\cmidrule (lr){11-13}Source&Target&BN&TL&None&BN&TL&None&BN&TL&None&BN&TL\\\midrule %
Kazakh&Karakalpak&6.3&62.7&39.0&39.2&\textbf {40.9}&34.7&35.8&\textbf {37.8}&36.0&38.5&\textbf {41.3}\\%
Karakalpak&Kazakh&5.7&63.3&48.6&47.7&\textit {46.6}&45.8&46.6&46.4&49.0&48.4&\textit {47.0}\\%
Uzbek&Karakalpak&6.0&60.5&43.2&43.6&\textbf {46.9}&37.7&38.2&\textbf {42.9}&51.3&51.2&\textit {49.4}\\%
Karakalpak&Uzbek&6.0&66.4&51.9&52.5&\textit {49.8}&49.8&50.4&48.9&52.7&53.3&\textit {50.9}\\%
Tatar&Chuvash&25.7&61.1&22.6&24.4&\textbf {26.1}&18.6&24.5&\textbf {28.9}&37.4&37.3&37.1\\%
Chuvash&Tatar&19.9&70.1&28.9&30.1&\textbf {31.5}&34.3&35.1&34.2&37.8&36.7&\textit {36.3}\\%
Kyrgyz&Tuvan&9.1&33.0&20.9&21.4&\textbf {23.0}&24.9&25.1&\textbf {26.1}&32.1&31.2&32.2\\%
Tuvan&Kyrgyz&7.4&34.6&31.4&31.3&31.1&32.2&32.2&32.4&37.0&36.4&\textit {35.5}\\%
Tatar&Bashkir&29.9&79.5&35.7&38.2&\textbf {42.1}&30.7&34.2&\textbf {41.2}&50.6&50.3&50.2\\%
Bashkir&Tatar&28.7&83.9&43.7&44.6&\textbf {45.9}&36.3&37.8&\textbf {44.0}&49.6&49.1&49.1\\%
Turkish&Crimean Tatar&21.1&61.0&31.3&31.5&\textbf {35.0}&33.6&33.4&\textbf {36.0}&40.0&38.4&39.3\\%
Crimean Tatar&Turkish&12.9&68.0&46.8&46.1&\textit {44.0}&47.5&46.8&\textit {45.3}&46.5&45.5&\textit {42.3}\\%
Uzbek&Uyghur&20.1&59.5&30.5&32.7&\textbf {34.6}&36.3&36.7&37.2&38.5&39.4&38.7\\%
Uyghur&Uzbek&6.2&60.7&41.0&41.1&\textit {38.7}&39.9&39.7&\textit {37.8}&40.0&40.0&\textit {38.3}\\%
Turkish&Turkmen&29.7&63.7&46.6&44.2&\textit {43.6}&40.3&39.8&39.8&50.0&47.3&\textit {45.5}\\%
Turkmen&Turkish&24.7&74.0&48.2&46.9&\textit {45.9}&46.6&45.7&\textit {44.8}&47.2&46.6&\textit {44.8}\\%
Azerbaijani&Turkmen&25.3&62.0&42.3&40.3&\textit {40.4}&32.4&37.0&\textbf {37.1}&44.0&42.2&\textit {42.0}\\%
Turkmen&Azerbaijani&23.4&61.9&42.0&40.8&\textit {41.0}&35.5&39.3&\textbf {39.3}&41.6&40.8&40.9\\%
\midrule Mean&&&&38.6&38.7&39.3&36.5&37.7&38.9&43.4&42.9&42.3\\\bottomrule %
\end {tabular}%
\end{adjustbox}
\caption{Translation on FLORES+ per direction and model (chrF++), without a dictionary (None) and with entries from BabelNet (BN) or \tl{} (TL). \emph{Words}: share of the running words in the source sentences that receive an entry. \textbf{Bold}: TL is above None and the 95\% interval of the difference excludes zero. \textit{Italics}: TL is below None in the same sense.}
\label{tab:mtdirections}
\end{table*}

\begin{table*}[!tb]
\centering
\small
\begin{adjustbox}{max width=\textwidth}
\begin {tabular}{llll}%
\toprule Condition&All&Weak&Strong\\\midrule %
BabelNet&$+$0.1 [$-$0.1; $+$0.3]&$+$0.8 [$+$0.5; $+$1.2]&$-$0.6 [$-$0.8; $-$0.3]\\%
TurkicLex&$+$0.4 [$+$0.1; $+$0.7]&$+$2.2 [$+$1.6; $+$2.8]&$-$1.4 [$-$1.8; $-$0.9]\\%
TurkicLex: open part only&$+$0.2 [$-$0.1; $+$0.4]&$+$1.5 [$+$1.0; $+$2.1]&$-$1.2 [$-$1.5; $-$0.8]\\%
TurkicLex: without inferred translations&$+$0.4 [$+$0.2; $+$0.7]&$+$2.2 [$+$1.7; $+$2.9]&$-$1.4 [$-$1.7; $-$0.9]\\%
TurkicLex: only words that BabelNet covers&$+$0.1 [$-$0.1; $+$0.3]&$+$0.9 [$+$0.6; $+$1.3]&$-$0.8 [$-$1.0; $-$0.5]\\%
\midrule No dictionary; script named&$+$0.3 [$+$0.1; $+$0.4]&$+$0.6 [$+$0.3; $+$0.8]&$-$0.1 [$-$0.2; $+$0.2]\\%
BabelNet; script named&$-$0.1 [$-$0.3; $+$0.1]&$+$0.5 [$+$0.2; $+$0.8]&$-$0.7 [$-$0.8; $-$0.4]\\%
TurkicLex; script named&$+$0.1 [$-$0.2; $+$0.4]&$+$1.6 [$+$1.2; $+$2.2]&$-$1.5 [$-$1.9; $-$1.2]\\\bottomrule %
\end {tabular}%
\end{adjustbox}
\caption{Gain in chrF++ points for all conditions, over the same prompt without entries, with 95\% intervals (mean over three models). \emph{Script named}: the prompt names the script of the target language. The row \emph{No dictionary; script named} is compared with the prompt that does not name the script.}
\label{tab:mtcontrols}
\end{table*}

\paragraph{Data.} FLORES+ \citep{burchell-etal-2024-findings} continues the FLORES benchmarks \citep{guzman-etal-2019-flores,goyal-etal-2022-flores,nllb2024} and has the same sentences in all languages. The Tuvan and Karakalpak parts are from \citet{kuzhuget-etal-2024-enhancing} and \citet{mamasaidov-shopulatov-2024-open}. We use 100 randomly selected devtest sentences, the same ones in all directions, and 99 in the Karakalpak directions, where one line is a copy of another. The directions pair each smaller language with one or two larger related languages (Table~\ref{tab:mtdirections}).

\paragraph{Prompt.} Each prompt has one sentence without context (Figure~\ref{fig:prompt}). The dictionary part has one line for each content word that the resource can translate, with up to three translations.

\paragraph{Lookup.} We look up the word itself and then its lemmas, which come from the forms in \tl{} for both resources. In \tl{}, we also search the spellings in other scripts. BabelNet writes many Chuvash words with Latin letters that look like the Cyrillic ones, and we replace them first.

\paragraph{Overlap with the test set.} YaTURK, one of the parallel corpora used for \tl{}, contains the FLORES sentences in five Turkic languages. We therefore leave out all inferred translations that would not be accepted without parallel corpora.

\paragraph{Models and scoring.} The models run with temperature~0 and without reasoning. The chrF++ score is computed over all sentences of a direction and then averaged over the directions. Less than 1\% of the translations are missing in each condition, mostly because the model repeats the same words. We score only the sentences that a model translated in all three conditions. The intervals are from 1,000 bootstrap samples.

\paragraph{Weak and strong directions.} We chose the limit of 40 chrF++ after a pilot on other sentences. To avoid using the same scores for grouping and for evaluation, we assign each pair of model and direction to a group on one half of the sentences and measure its gain on the other half. We then swap the halves and average the results. On average, 28.5 of the 54 pairs are weak.

\paragraph{Models and directions.} In weak directions, the gain is \mtWeakTL{} points with \tl{} (Gemma \mtWeakGemma{}, Qwen \mtWeakQwen{}, DeepSeek \mtWeakDeepSeek{}) and \mtWeakBN{} with BabelNet. In strong directions, it is \mtStrongTL{} and \mtStrongBN{}. The gains are largest from Tatar into Chuvash, between Tatar and Bashkir, and into Karakalpak.

\paragraph{Control conditions.} Table~\ref{tab:mtcontrols} uses only the sentences that a model translated in all nine conditions, so its numbers differ slightly from those in Table~\ref{tab:mt}. If we use \tl{} only for the words that BabelNet also covers, the gain in weak directions is similar to that of BabelNet. The larger gain of the full graph thus comes from covering more words. If we leave out the inferred translations, the result does not change. The gain is smaller if the prompt names the target script or if only the open part of \tl{} is used.

\section{Topic Classification}
\label{app:topic}

\paragraph{Data.} SIB-200 has 701 training and 204 test sentences per language, taken from FLORES \citep{adelani-etal-2024-sib}. It includes ten of our 13 languages. For Chuvash, Karakalpak and Tuvan, we take the test sentences from FLORES+ and the topic from the SIB-200 sentence with the same number. For Karakalpak, only 114 of them are available.

\paragraph{Translation of the training data.} A word is looked up as in the translation experiment, and we take the best-ranked candidate in the script of the test sentences.

\paragraph{Classifiers.} The n-gram classifier is a logistic regression ($C=10$) on lower-cased character 2- to 5-grams with TF-IDF weights. For XLM-R, we fine-tune the base model for 20 epochs with a learning rate of $2 \cdot 10^{-5}$ and a batch size of 16, and report the mean of \tcSeeds{} runs with different random seeds. The settings are not tuned. The intervals are from 10,000 bootstrap samples of the test sentences, in which a sentence is drawn together with its translations in all languages. Over all 13 languages, the gain of XLM-R is \tcXAllTL{} points with \tl{} and \tcXAllBN{} with BabelNet, and the difference between the two is \tcXAllTLBN{}. For the six languages in the training data of XLM-R, the changes are \tcXKnownTL{} and \tcXKnownBN{}.

\end{document}